# Social touch from a humanoid robot can modulate medial frontal negativity

**Haruaki Fukuda[1,2]*, Masahiro Shiomi[3], Kayako Nakagawa[4], and Kazuhiro Ueda[5]**

1 School of Social Data Science, Hitotsubashi University, Tokyo, Japan
2 Brain Research Center, Hitotsubashi Institute for Advanced Study (HIAS-BRC), Hitotsubashi University, Tokyo, Japan
3 Graduate School of Engineering, Kyoto University, Kyoto, Japan
4 Karakuri products Inc., Tokyo, Japan
5 Department of General System Studies, the University of Tokyo, Tokyo, Japan
Correspondence to:
Haruaki Fukuda
School of Social Data Science, Hitotsubashi University
2-1 Naka, Kunitachi, Tokyo 186-8002 Japan
email: haruaki.fukuda@r.hit-u.ac.jp
phone: +81-3-5497-4463

## Abstract

This study explored the emotional effects of social touch in human–robot interaction (HRI) by examining participants’ responses to the Ultimatum Game (UG). Social touch can be used to reduce stress, convey affection and build trust; however, its emotional effect in HRIs remains underexplored. We hypothesized that a robot’s touch could modulate emotional responses to unfairness in the UG. To investigate this, brain activity in response to unfair proposals in the social game was measured, comparing participants who were touched by a humanoid robot (gentle stroking of the back of the hand; the “touch” group) to those who were not touched (the “no-touch” group). Since the amplitude of medial frontal negativity is correlated with feelings of unfairness, we used electroencephalography to measure brain activity and compared the results between the two groups. Our findings showed that the no-touch group exhibited a greater medial frontal negativity amplitude than the touch group when presented with unfair proposals. These findings suggest that touch from a robot can inhibit feelings of unfairness, enhance positive feelings towards the robot, and improve the overall interaction with social robots.

---

## Introduction

Touch is an important communication channel for conveying affection, friendships, and empathy; it helps build trust and reduces stress[1–4]. The type of emotion that accompanies touch can also be easily inferred[5]. Recently, touch communication has gained attention in studies on human–robot interaction (HRI)[6,7]. For example, touch is known to have therapeutic effects that promote mental and physical health by calming the mind of the person being touched. Eckstein et al.[8] suggested that robotic touch has a calming effect and alters the way stress is handled, thereby promoting mental and physical health in addition to human–human interaction. Sefidgar et al.[9] showed that participants who interacted with a breathing animal-like robot experienced significant reductions in heart and respiration rates and reported feeling calmer and happier than those who interacted with a non-breathing robot.

These effects are often linked to physiological measurements, such as heart rate and blood pressure, which are strongly associated with stress, relaxation, and emotional responses[10,11]. For instance, Sumioka et al.[12] found a significant reduction in levels of cortisol, the so-called “stress hormone,” in those who conversed with a huggable device like human–human touch. Brain activity measured using electroencephalography (EEG) can also be used in HRI studies. Keshmiri et al.[13] and Sumioka et al.[14] discovered that participants listening to stories from a speaker inside a huggable device (Hugvie) whilst hugging it exhibited different brainwaves than when they listened to the speaker alone. This was interpreted as a relaxation effect of Hugvie’s hugging.

Touch is believed to induce positive feelings towards a person performing it, and HRI studies have aimed to confirm these emotional effects. Nakagawa et al.[15] showed that a robot’s touch could enhance motivation for simple monotonous tasks. Bickmore et al.[16] conducted experiments using an agent capable of synchronizing physical touch with speech and other nonverbal behaviors to express empathy. The results indicated that hand squeeze pressure and the number of squeezes affected users' perceptions of arousal, whereas squeeze duration influenced valence. When combined with facial displays and speech prosody, touch had little effect, but improved relationship perceptions in comforting interactions for users comfortable with being touched. Willemse and van Erp[17] also showed that robotic touches attenuated physiological stress responses and increased the perceived intimacy with robots, although they did not affect prosocial behavior.

Thus, although the calming effects of social touch have been confirmed in various ways, their impact on positive emotions has not yet been fully established. Willemse et al.[18] failed to replicate the emotional effects of social touch and found no positive results in the physiological, emotional, or behavioral measurements. They suggested that social touch effects are often overlooked in HRI, possibly because they are relatively small and temporary, making them difficult to observe. Therefore, it is crucial to create situations in which such effects can be observed. In addition, capturing emotional changes through questionnaires or self-reports is challenging.

To examine the emotional effects of social touch, we set up an economic game with a robot expected to elicit strong emotional responses and performed EEG measurements.

Based on previous studies, we hypothesized that interpersonal touch mitigates inequity-related aversive emotions regarding monetary outcomes. The Ultimatum Game (UG) has been widely used to measure these emotions and examine beneficiaries’ tolerance of unfairness. In the UG, one of the two players (the proposer) receives a sum of money to divide between himself/herself and the other player (the responder). The proposer splits the money in any way he or she wishes, or they can opt to retain the entire amount. The responder can either accept or reject a proposal. If the responder accepts the proposal, money is divided as proposed. In contrast, if the responder rejects the proposal, neither player receives money. According to the self-gain maximization principle, responders should accept any proposal because something is better than nothing; however, this economically rational behavior is rarely observed in practice. When faced with unfair divisions, responders often reject proposals, suggesting that emotional responses to unfair proposals lead to irrational decision-making. Therefore, we chose to use the UG to examine the effects of social touch on the modulation of participants’ emotional responses to unfair offers.

To evaluate participants’ emotions during the UG, we investigated medial frontal negativity (MFN), which represents a family of negative event-related brain potentials (ERPs) suggested to reflect the motivational/affective evaluation of negative outcomes[19–22]. Several studies have shown that MFN reflects social emotions including feelings of unfairness[19,23‐26]. Specifically, Boksem et al.[24] found that the MFN amplitude increased when unfair offers were proposed compared with fair offers, and that the difference between the amplitude of the MFN in response to unfair and fair offers was more pronounced among participants with higher concerns about fairness.

The main aim of this study was to elucidate whether a robot’s touch elicits brain responses associated with emotional responses, especially feelings of unfairness, during the UG. Sanfey et al.[27] reported that brain responses during the UG differ depending on whether the experiment uses a human vs. computer or a human vs. human setup. We hypothesized that if social touch has emotional effects in the UG and intimacy and positive feelings for the robot are elicited, activation of the MFN could differ with and without touch. Thus, we investigated whether touch from a humanoid robot changes the brain responses to an unfair situation.

The current study aimed to examine the following: (1) whether a robot partner can elicit brain responses associated with feelings of unfairness, and (2) whether social touch from the robot can modulate this emotional response. Specifically, we examined the difference in the MFN amplitude between the touch and no-touch conditions when an unfair division was proposed in the UG to evaluate the emotional effects of the robot’s social touch.

# Results

## Behavioral results: acceptance rate and questionnaire

We conducted an experiment involving the repeated UG sessions with a humanoid robot as the opponent, where the robot always played the proposer role and the participant played the responder role. There were 20 repetitions, during which the robot made an unfair offer in randomly chosen 4 trials (Figure 1a). Participants were randomly assigned to either the touch group or the no-touch group. In the touch group, the robot gently stroked the back of the participant's hand with each offer (Figure 1b). In the no-touch group, the robot only made verbal suggestions. The robot's lines were identical in both groups.

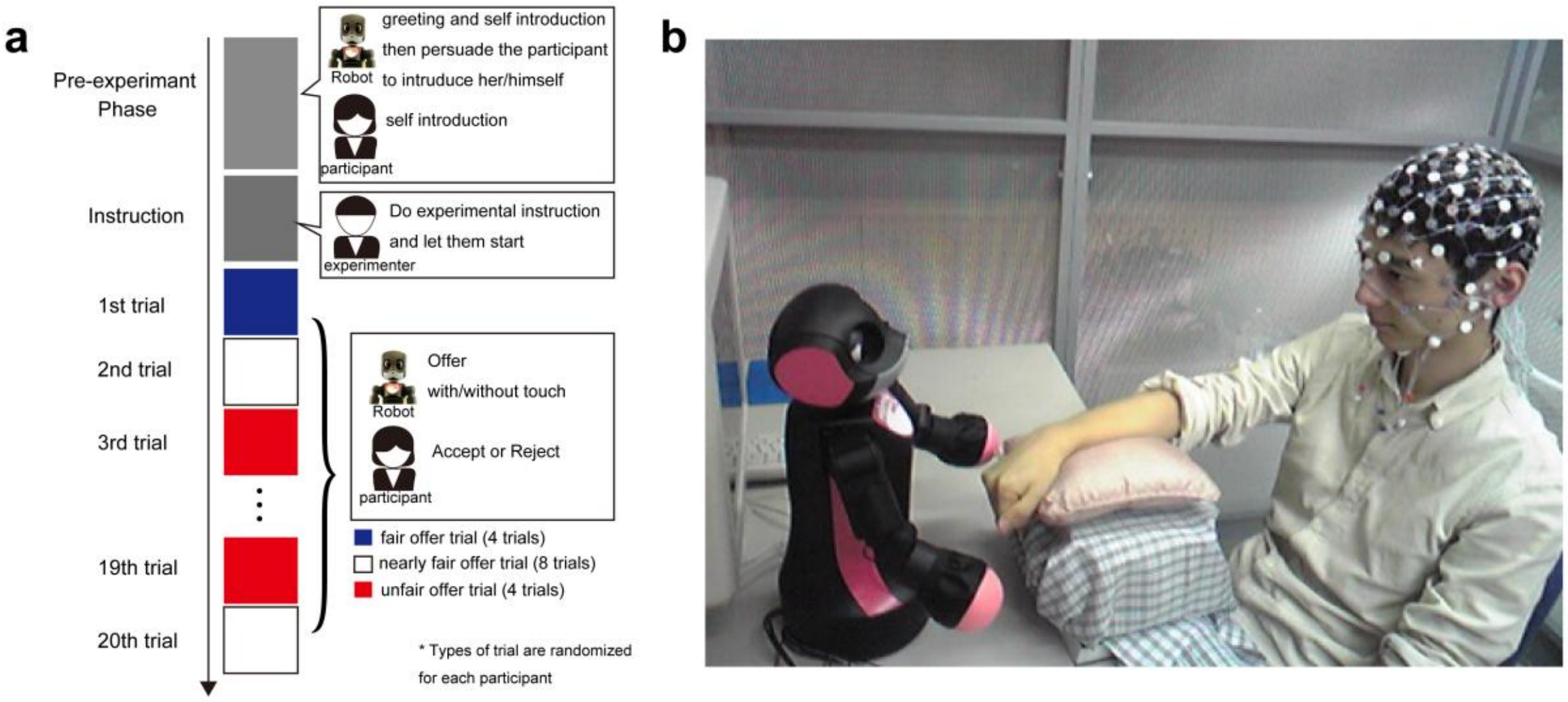

Figure 1. Experimental procedure and setting. (a) In the pre-experimental phase, participants familiarized themselves with the humanoid robot. Instructions were provided to both the participant and the robot, and the experimental trials were performed. The robot’s dialogue was controlled by the experimenter in another room, and each action performed by the robot was designed to be suited to the corresponding dialogue. (b) Photograph of the robot used in the experiment. Participants sat facing the robot with their right arm on the armrest.

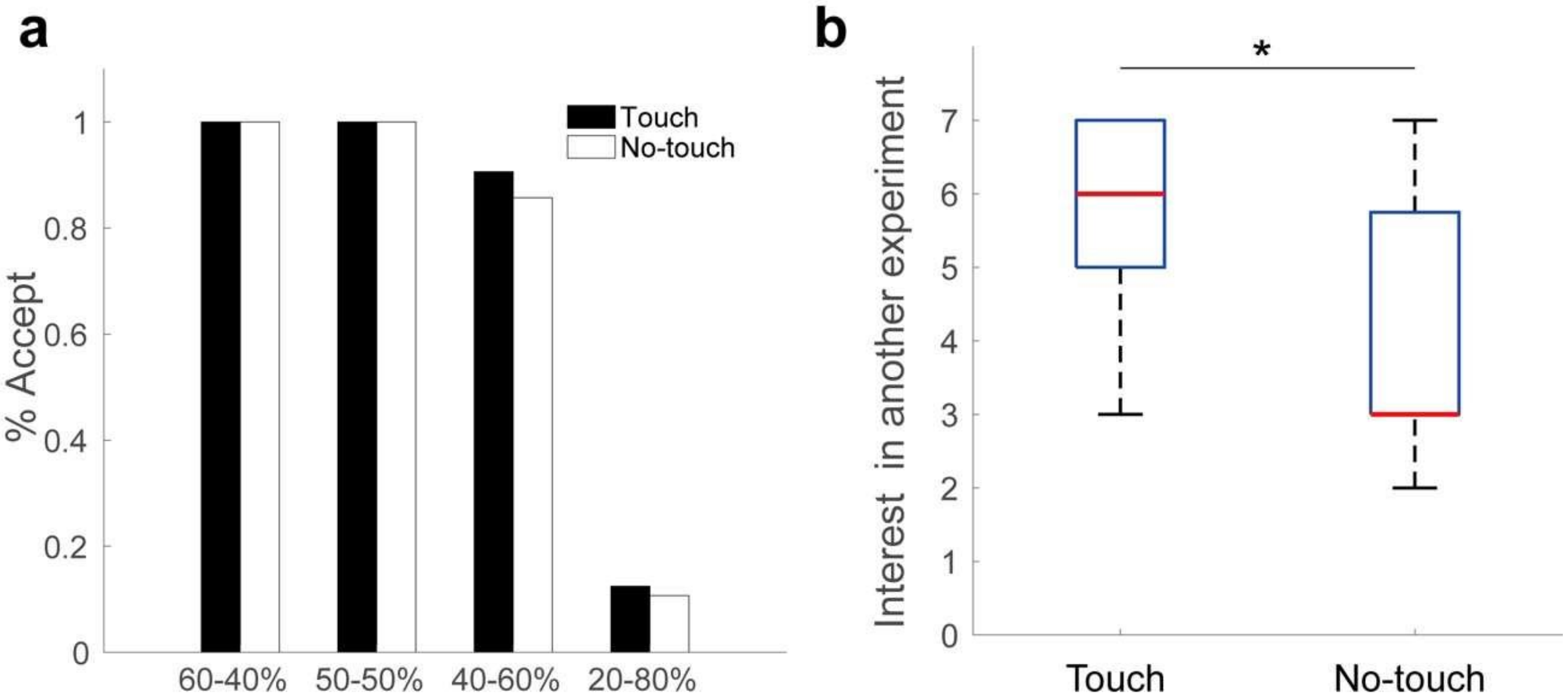

Figure 2. Behavioral results. (a) Bar graphs illustrating the acceptance rates for each type of proposal; 50%–50% indicates a fair proposal and 20%–80% indicates an unfair proposal. (b) Box plot illustrating participants’ interest in participating in another experiment. Those in the touch group were significantly more interested in future participation than those in the no-touch group, as indicated by responses provided using a 7-point semantic differential scale. Red lines indicate the median value within each group; box limits indicate the top and bottom quartiles; and whiskers represent 1.5 times the interquartile range.

All participants accepted all fair proposals and rejected almost all unfair proposals ($\chi2 = 0.065$, $df = 3$, $p = 0.996$, Figure 2a). We did not observe any difference in the participants’ responses in the UG between the touch and no-touch groups. The high rejection rate for unfair proposals suggests that participants in both the touch and no-touch groups experienced comparable feelings of unfairness.

The results of the post-experiment questionnaire, in which participants rated eight items (intimacy, honesty, trust, intelligence, extroversion, kindness, attachment, and willingness to participate in future experiments) are shown in Table 1. Only the participants’ willingness to participate in another experiment with the same robot differed significantly between the groups (Figure 2b); those in the touch group were more interested in participating again than those in the no-touch group ($t(13) = 2.245$, $p = 0.043$, Cohen’s $d = 1.162$; $p = 0.044$ in the bootstrap test).

Table 1. Summary of the results of the post-experimental questionnaire
The mean and standard deviation (SD) of the ratings for each question, t-statistics, and p-values between the conditions are shown. We found significant differences only for the future-experiment item.

| | **Mean** | **Mean** | **SD** | **SD** | **t-statistics** | **p-value** | **Cohen’s d** |
|---|---|---|---|---|---|---|---|
| | **Touch** | **No touch** | **Touch** | **No touch** | | | |
| Intimacy | 4.38 | 3.29 | 1.654 | 0.700 | 1.509 | 0.155 | 0.781 |
| Honesty | 3.38 | 3.29 | 0.696 | 1.030 | 0.185 | 0.856 | 0.095 |
| Trust | 3.50 | 3.43 | 1.118 | 0.904 | 0.126 | 0.902 | 0.065 |
| Intelligence | 3.25 | 3.14 | 1.090 | 0.833 | 0.197 | 0.847 | 0.102 |
| Extroversion | 4.38 | 4.29 | 0.992 | 0.700 | 0.185 | 0.856 | 0.095 |
| Kindness | 2.88 | 2.43 | 0.781 | 0.904 | 0.956 | 0.357 | 0.495 |
| Attachment | 4.50 | 3.71 | 0.866 | 0.700 | 1.783 | 0.098 | 0.923 |
| Future experiment | 5.75 | 4.00 | 1.299 | 1.512 | 2.245 | 0.043* | 1.162 |

## Difference in the amplitude of the medial frontal negativity between the touch and no-touch groups

The mean ERP waves in the frontal region in both groups are shown in Figure 3. Negative components were observed 200–300 ms after unfair proposals in the no-touch group. We therefore identified this negative component as the MFN. We examined the peak amplitude of the MFN for each participant using a peak-detection algorithm (peakdetect2 in Fieldtrip, http://www.fieldtriptoolbox.org, with the minimum threshold set to 0) for the averaged wave within the range of 200–300 ms. Figure 4 shows the mean peak amplitudes. A two-way analysis of variance (ANOVA) comparing the peak data (two conditions [fair and unfair proposals] × two groups [touch and no-touch]) showed a significant interaction effect [$F(1,13) = 6.35$, $p = 0.026$, $\eta2 = 0.328$]. The difference in mean peak amplitudes between fair and unfair proposals was significant only in the no-touch group ($F(1,13) = 8.93$, $p = 0.011$, $\eta2 = 0.407$; touch group: $F(1,13) = 0.33$, $p = 0.580$, $\eta2 = 0.025$). Therefore, MFN was observed for unfair proposals in the no-touch group, but not in the touch group.

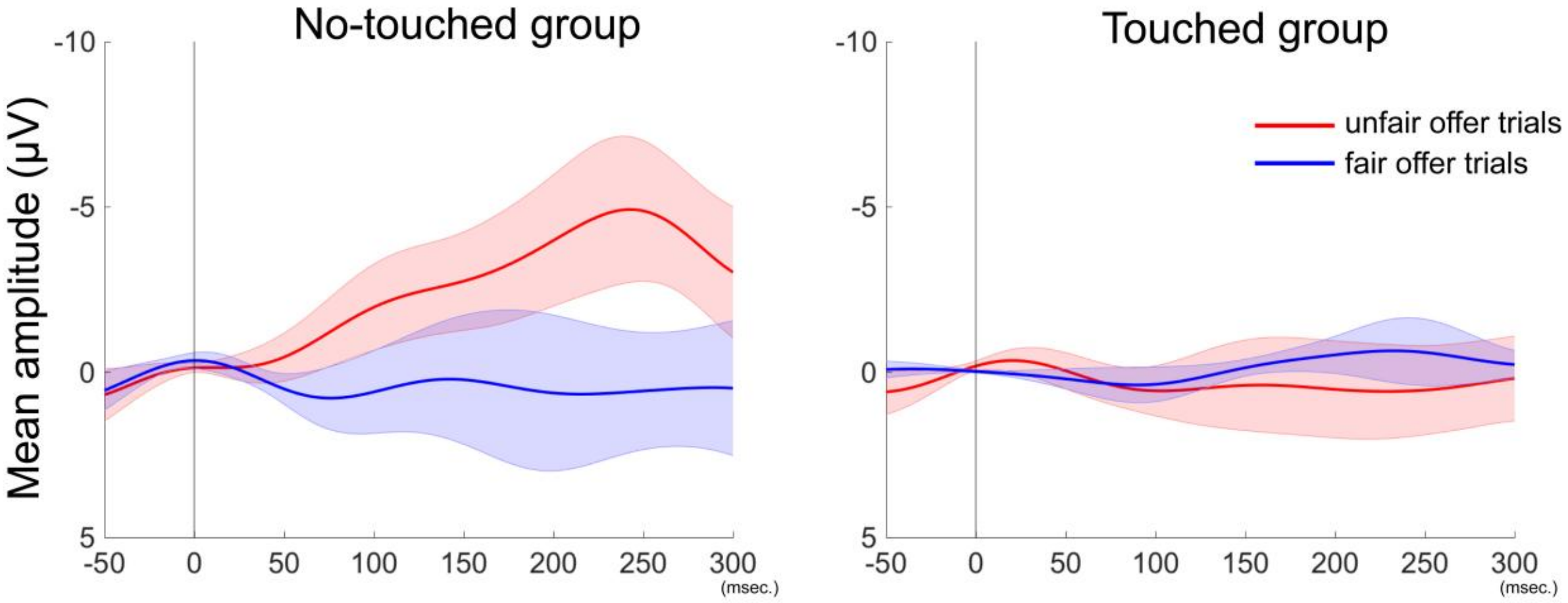

Figure 3. Grand mean wave amplitudes for both groups. The timing of each proposal was set to 0 ms. We defined medial frontal negativity as a negative component within 200–300 ms, that differed in amplitude in response to fair or unfair proposals in the no-touch group. Solid lines represent grand means, and shaded regions represent the standard error of the mean across participants. The y-axis was inverted for illustrative purposes.

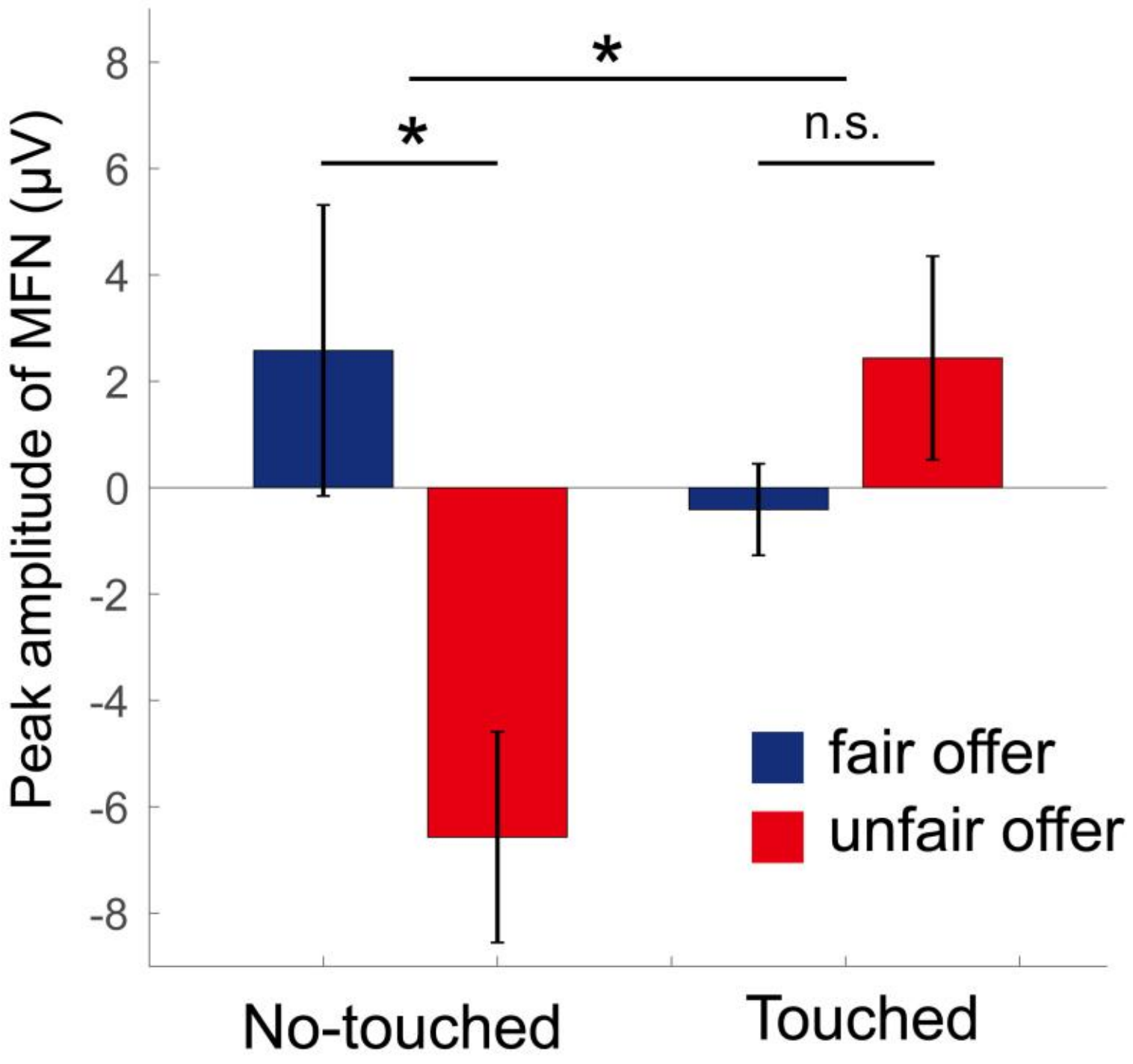

Figure 4. Peak amplitude of medial frontal negativity. A significant interaction effect (group × condition) was observed, suggesting that the peak amplitude of medial frontal negativity (MFN) was significantly larger (more negative) in response to unfair proposals than fair proposals in the no-touch group. Error bars represent the standard error of the mean peak MFN amplitudes across participants. Abbreviations: n.s., not significant.

For further confirmation, we conducted a decoding analysis using a support vector machine (SVM) to determine whether we could classify the participants into touch or no-touch groups using only EEG signals for unfair proposals. The EEG signals were downsampled to 12 Hz and used to train SVM classifiers. The accuracy rate for the classification of participants into two groups via leave-one-participant-out cross-validation was 80.0%. We performed a permutation test to examine the statistical significance. The labels (touch and no-touch groups) were shuffled, and their accuracy rates were calculated. This procedure was repeated 10,000 times to determine the distribution of the permutation accuracy rate. As this distribution represents the null hypothesis, the one-tailed p-value was calculated as the proportion of permutations that yielded an accuracy rate of 80.0% or higher. The results showed that the cross-validated accuracy rate (80.0%) was significant ($p = 0.012$), indicating that the EEG signals captured the differences in responses in unfair trials between the touch and no-touch groups.

## Discussion

Both behavioral and EEG analyses revealed that participants in the touch group felt more positive towards the robot that offered unfair proposals than those in the no-touch group, indicating that a robot’s touch could be considered to have the emotional effects of social touch. This is congruent with the results of social psychology studies reporting the social touch effect in human–human and human-robot interactions[28–30]. Our results suggest that the social touch effect occurs in response to HRIs.

While the post-experiment questionnaire indicated that participants’ willingness to participate in a similar experiment was enhanced by the robot’s touch, we did not find any significance in the other questions. This is not consistent with previous studies which reported the effects of social touch on intimacy, friendship, and trust[15, 31–33]. One possible reason for this is that the robots we used behaved in a sufficiently human-like and social manner, even in the no-touch group, and that the touch itself might not have changed the impression of the robot significantly. This result suggests that a robot’s touch has a positive emotional influence on the participants, altering their impressions of the robot without changing their decisions. One might argue that the level of interest in the game may have differed between the two groups. We did not directly measure participants’ interest levels during the experiment; however, their decisions in the UG were comparable between the groups, suggesting that level of interest in the UG was consistent. Therefore, the only difference between the groups was the presence or absence of touch. The difference in questionnaire responses could be attributed to the social touch effect.

The amplitude of the MFN was significantly greater in response to unfair proposals than fair proposals in the no-touch group. This is consistent with a previous study involving human–human interactions, which showed that the MFN amplitude increases when unfair, rather than fair, proposals are offered in the UG[24]. Unfair proposals from humanoid robots could elicit strong emotional responses from the participants. In contrast, we did not observe a significant MFN effect in the touch group, suggesting that emotional responses to unfair proposals were inhibited by the robot’s touch. Interpersonal touch is known to make others more generous in social psychology. For example, Crusco and Wetzel[28] showed that waitresses who touched customers received larger tips than those who did not. They called this effect the “Midas touch,” suggesting that touch makes money because, in Greek mythology, Midas is said to have been able to change everything he touched to gold. In addition, Guéguen and Fischer-Lokou[29] showed that bus drivers were more likely to grant a free ride to passengers who touched them than to those who did not.

Moreover, the group the participants were involved in could be classified using the SVM, and the cross-validated accuracy was significantly higher than that of random classification. This suggests that classifiers trained on data from other individuals can generalize to new users and that robots can adjust their behavior using EEG signals to facilitate better communication.

In our study, the acceptance rates for unfair proposals were not influenced by the robot touch. Willemse et al.[18] examined whether a robot’s touch could exert a social influence under natural conditions and did not find any significant effects. They posited that a robot’s touch could elicit social responses only when specific boundary conditions were satisfied. Rosenberger et al.[33] also showed that social touch does not increase prosocial behavior in the absence of meaningful social and psychological connotations. As emotional responses would be relatively weak in our experimental setting, touch might not be found to significantly affect participants’ behavior, although it might have affected emotional responses. This emotional effect may be the underlying motivation for real-life social interactions.

The use of only one robot is a limitation of this study. Although our robot could communicate with the participants via human-like gestures, the results may have been affected by features such as the appearance of the robot. In human studies, the features of the proposer are known to influence the acceptance ratio in the UG[34]. A previous study[35] investigated the effects of robot appearance on a UG by comparing an android robot with a masculine appearance, a humanoid robot with a mechanical appearance, a computer terminal, and a human experimenter. The rejection ratios for the humanoid and android robots decreased after a short conversation with the robot in the same manner as for the human experimenter. The rejection ratio of the computer terminal increased, suggesting that the robot’s appearance influenced participants’ responses in the UG. An investigation of appearance effects in relation to social touch and UG is beyond the scope of this study but is warranted in future work.

One of the goals of HRI studies is to present robots as social entities that can communicate with users in a manner similar to human–human interactions. Our findings suggest that robotic touch facilitates this type of communication. Researchers have proposed the utility of social touch in communication technology (e.g., virtual reality)[36,37]. In addition, HRI is expected to optimize the physical embodiment of robots to realize touch communication, thereby enabling smooth interactions with users.

## Conclusions

In summary, the MFN is inhibited by the robot’s touch, indicating that the robot's touch mitigates participants’ feelings of unfairness during the UG. This may contribute to the achievement of important goals in HRI, such as the realization of social robots.

# Methods

## Participants

We recruited 17 right-handed graduate and undergraduate students (six female) aged 18–24 years (mean: 20.4 years, SD: 1.33) for the present study. Sample size was determined by referring to previous studies with the same analytical purpose[21,24]. All participants were pre-assessed to exclude those with histories of neurological or psychiatric illnesses. All the participants provided written informed consent to participate in this study. This study and all protocols were approved by the ethics committee of the university to which the last author belongs. Two participants were excluded from the analysis because of difficulties in recording their EEG data; therefore, 15 participants were included in the analysis. The participants were randomly assigned to either the touch group ($n = 8$) or the no-touch group ($n = 7$). They were informed that they would receive 1200 yen (roughly $10) for their participation as well as the mean amount of rewards for the outcomes of the 20 UGs as an additional fee.

## Robot and apparatus

We used a Geodesic EEG System 300 and HydroCel Geodesic Sensor Nets 64ch (Electrical Geodesics, Inc., Eugene, OR, USA) to acquire EEG data, and a small communication robot, Robovie-mR2 (ATR Robotics, Figure 1b), as the partner in the UG. The robot’s motions and utterances were pre-programmed, triggered by the experimenter, and performed according to the Wizard of Oz procedure used in a previous study[15]. The experimenter (hereafter called the “controller”) was sitting out of the participants’ view and controlled the robot with programmed actions and dialogue. The controller made the robot talk by choosing one of the prepared utterances through a PC connected to the robot, to produce natural communication with the participants. Each utterance was accompanied by natural robot gestures, including hand actions, eye orientation, and head movements. The utterances used were: “Nice to meet you. My name is Robovie.” “Thank you for your participation,” “My proposal is X yen for your portion,” “Accept or reject,” “Let's go to the next game,” “Yes,” “No,” “I don't know,” and “I see.” All communication was conducted in Japanese.

## Experimental procedure

We measured the MFN amplitude when an unfair proposal was offered in the UG in two conditions: where a robot touched the participant (i.e., stroking the back of the hand) when an unfair proposal was offered (these participants were categorized as the “touch group”), and where unfair proposals were offered without any touch from the robot (the “no-touch group”). The MFN amplitudes were compared between the groups using between-subject analysis.

Each participant performed 20 UG trials with the robot, and EEG data were recorded. In all trials, the robot was the proposer, and the participant was the responder. Under the touch condition, the robot stroked the back of the participant’s right hand while offering a proposal. Over 20 experimental trials, the robot offered unfair proposals (80%–20% division of the reward) in four trials and fair proposals (50%–50% division) in eight trials. In the other eight trials, almost fair proposals (60%–40% and 40%–60% divisions) were offered.

The participants were seated at a desk facing the robot in a shielded experimental room. There was a human facilitator for the UG who was naïve to the purpose of the experiment and a human controller (HF, the first author of this paper). The facilitator provided instructions to the robot and the participant and treated the participant and robot equally throughout the experiment. Initially, the facilitator encouraged the robot and the participant to introduce themselves to each other; the robot uttered a word of greeting, followed by its name, Robovie. The participants greeted the robot and stated their names. The facilitator then explained the instructions for the UG and asked the participants to inhibit their motion and blinking at the time of the robot’s proposal to provide clean EEG measurements. In response to the cue, “Let’s start,” from the facilitator, the robot offered its proposal, and then the participant stated their decision (“accept” or “reject”). Following the participant’s decision in each trial, the robot said, “Let’s go to the next game” to move to the next trial. After the completion of 20 trials, the robot thanked the participants and participants were asked to answer the post-experimental questionnaire, including the following question: “We are planning to conduct another experiment using the same robot, and we would like to send information by e-mail. Are you interested in participating in this experiment?” Responses were provided on a 7-point scale ranging from 1 (never interested) to 7 (very interested).

Preliminary results from a part of EEG data were presented in Fukuda et al.[38].

## Statistical analysis

As the data for the questionnaire responses were not normally distributed ($p < 0.001$ for both the touch and no-touch groups from the one-sample Kolmogorov–Smirnov test), we performed a bootstrap test with 10,000 iterations to remove the assumptions of the normal distribution[39]. For this, we resampled the original data to obtain a set of bootstrapped samples of the same size and repeated this resampling procedure 10,000 times to obtain 10,000 bootstrapped sets. We then created an estimated distribution of the two groups from the resampled data to perform bootstrap hypothesis testing and to determine the probability in a two-tailed manner[40].

## Recording and analysis of EEG data

We recorded EEG data using a 64ch geodesic sensor net, which was online bandpass filtered from 0.1–100 Hz and sampled at 500 Hz via Netstation acquisition software and EGI amplifiers (Electrical Geodesics Inc (EGI), USA). Electrode impedance was kept below 30 kΩ, as recommended by EGI guidelines. A 40-Hz digital low-pass filter was applied offline to the continuous EEG data. Artifact-laden trials (>50 μV) were rejected, and eye-movement artifacts were corrected using the Gratton, Coles, and Donchin method[41]. Data were baseline-corrected (the baseline was calculated for 200 ms pre-stimulus) and converted to an average reference. ERPs were averaged for each group.

We compared the amplitudes of the MFN, defined as a negative ERP component with a peak in the center of the frontal region (Fz), approximately 250 ms after each proposal, between the touch and no-touch groups. We used data from channel Fz for the main analysis because the MFN could be detected in multiple electrodes in the frontal area around Fz.

## Post experimental questionnaire

The questionnaire was administered at the end of each experiment. The questionnaire consisted of the following eight items: (1) I felt a sense of intimacy with the robot. (2) I felt a sense of honesty from the robot. (3) I felt a sense of trust in the robot. (4) I felt a sense of intelligence from the robot. (5) I felt that the robot was extroverted. (6) I felt a sense of kindness from the robot. (7) I felt a sense of attachment to the robot. (8) In the future, we plan to conduct additional experiments. We would like to invite some participants from this experiment to participate. May we contact you to request your participation in future experiments? Each participant answered this questionnaire on a seven-point scale (1 = not at all, 2 = very little, 3 = slightly, 4 = neutral, 5 = somewhat, 6 = quite a bit, and 7 = very much). The questionnaire was written in Japanese.

# References

[1] Field, T. Touch (MIT, 2014).

[2] Gallace, A. & Spence, C. The science of interpersonal touch: an overview. Neurosci. Biobehav. Rev. 34, 246-259 (2010).

[3] Dunbar, R. I. M. The social role of touch in humans and primates: behavioural function and neurobiological mechanisms. Neurosci. Biobehav. Rev. 34, 260-268 (2010).

[4] Saarinen, A., Harjunen, V., Jasinskaja-Lahti, I., Jääskeläinen, I. P. & Ravaja, N. Social touch experience in different contexts: a review. Neurosci. Biobehav. Rev. 131, 360-372 (2021).

[5] Hertenstein, M. J., Holmes, R., McCullough, M. & Keltner, D. The communication of emotion via touch. Emotion 9, 566-573 (2009).

[6] van Erp, J. B. F. & Toet, A. Social touch in human-computer interaction. Front. Digit. Humanit. 2, 1–14 (2015).

[7] Spezialetti, M., Placidi, G. & Rossi, S. Emotion recognition for human-robot interaction: recent advances and future perspectives. Front. Robot. AI 7, 532279 (2020).

[8] Eckstein, M., Mamaev, I., Ditzen, B. & Sailer, U. Calming effects of touch in human, animal, and robotic interaction—scientific state-of-the-art and technical advances. Front. Psychiatry 11, 555058 (2020).

[9] Sefidgar, Y. S. et al. Design and evaluation of a touch-centered calming interaction with a social robot. IEEE Trans. Affective Comput. 7, 108–121 (2016).

[10] Kothig, A., Munoz, J., Akgun, S. A., Aroyo, A. M. & Dautenhahn, K. Connecting humans and robots using physiological signals–closing-the-loop in HRI in 30th IEEE International Conference on Robot & Human Interactive Communication (RO-MAN) 735-742 (2021).

[11] Roy, R. N., Drougard, N., Gateau, T., Dehais, F. & Chanel, C. P. C. How can physiological computing benefit human-robot interaction? Robotics 9, 100 (2020).

[12] Sumioka, H., Nakae, A., Kanai, R. & Ishiguro, H. Huggable communication medium decreases cortisol levels. Sci. Rep. 3, 3034 (2013).

[13] Keshmiri, S., Sumioka, H., Nakanishi, J. & Ishiguro, H. Bodily-contact communication medium induces relaxed mode of brain activity while increasing its dynamical complexity: a pilot study. Front. Psychol. 9, 1192 (2018).

[14] Sumioka, H., Keshmiri, S. & Ishiguro, H. Information-theoretic investigation of impact of huggable communication medium on prefrontal brain activation. Adv. Robot. 33, 1019-1029 (2019).

[15] Nakagawa, K. et al. Effect of robot's active touch on people's motivation in Proceedings of the 6th International Conference on Human-Robot Interaction 465-472 (2011).

[16] Bickmore, T. W., Fernando, R., Ring, L. & Schulman, D. F. Empathic touch by relational agents. IEEE Trans. Affective Comput. 1, 60-71 (2010).

[17] Willemse, C. J. A. M. & van Erp, J. B. F. Social touch in human–robot interaction: robot-initiated touches can induce positive responses without extensive prior bonding. Int. J. Soc. Robot. 11, 285-304 (2019).

[18] Willemse, C. J. A. M., Toet, A. & van Erp, J. B. F. Affective and behavioral responses to robot-initiated social touch: toward understanding the opportunities and limitations of physical contact in human-robot interaction. Front. ICT 4, 12 (2017).

[19] Boksem, M. A. S., Tops, M., Kostermans, E. & De Cremer, D. Sensitivity to punishment and reward omission: evidence from error-related ERP components. Biol. Psychol. 79, 185-192 (2008).

[20] Boksem, M. A. S., Tops, M., Wester, A. E., Meijman, T. F. & Lorist, M. M. Error-related ERP components and individual differences in punishment and reward sensitivity. Brain Res. 1101, 92-101 (2006).

[21] Gehring, W. J. & Willoughby, A. R. The medial frontal cortex and the rapid processing of monetary gains and losses. Science 295, 2279-2282 (2002).

[22] Masaki, H., Takeuchi, S., Gehring, W. J., Takasawa, N. & Yamazaki, K. Affective-motivational influences on feedback-related ERPs in a gambling task. Brain Res. 1105, 110-121 (2006).

[23] Tops, M., Boksem, M. A. S., Wester, A. E., Lorist, M. M. & Meijman, T. F. Task engagement and the relationships between the error-related negativity, agreeableness, behavioral shame proneness and cortisol. Psychoneuroendocrinology 31, 847-858 (2006).

[24] Boksem, M. A. S. & De Cremer, D. Fairness concerns predict medial frontal negativity amplitude in ultimatum bargaining. Soc. Neurosci. 5, 118-128 (2010).

[25] Cavanagh, J. F. & Allen, J. J. B. Multiple aspects of the stress response under social evaluative threat: an electrophysiological investigation. Psychoneuroendocrinology 33, 41-53 (2008).

[26] Tucker, D. M., Luu, P., Frishkoff, G., Quiring, J. & Poulsen, C. Frontolimbic response to negative feedback in clinical depression. J. Abnorm. Psychol. 112, 667-678 (2003).

[27] Sanfey, A. G., Rilling, J. K., Aronson, J. A., Nystrom, L. E. & Cohen, J. D. The neural basis of economic decision-making in the Ultimatum Game. Science 300, 1755-1758 (2003).

[28] Crusco, A. H. & Wetzel, C. G. The Midas touch: the effects of interpersonal touch on restaurant tipping. Pers. Soc. Psychol. Bull. 10, 512-517 (1984).

[29] Guéguen, N. & Fischer-Lokou, J. Another evaluation of touch and helping behavior. Psychol. Rep. 92, 62-64 (2003).

[30] Shiomi, M., Nakagawa, K., Shinozawa, K., Matsumura, R., Ishiguro, H. & Hagita, N. Does a robot’s touch encourage human effort? Int. J. Soc. Robot. 9, 5-15 (2017).

[31] Hieida, C., Abe, K., Nagai, T. & Omori, T. Walking hand-in-hand helps relationship building between child and robot. J. Robot. Mechatron. 32, 8-20 (2020).

[32] Nie, J., Pak, M., Marin, A. L. & Sundar, S. S. Can you hold my hand? Physical warmth in human-robot interaction in Proceedings of the 7th Annual ACM/IEEE International Conference on Human-Robot Interaction 201-202 (2012).

[33] Rosenberger, L. A., Ree, A., Eisenegger, C. & Sailer, U. Slow touch targeting CT-fibres does not increase prosocial behaviour in economic laboratory tasks. Sci. Rep. 8, 7700 (2018).

[34] Marchetti, A., Castelli, I., Harlé, K. M. & Sanfey, A. G. Expectations and outcome: the role of proposer features in the Ultimatum Game. J. Econ. Psychol. 32, 446-449 (2011).

[35] Nishio, S., Ogawa, K., Kanakogi, Y., Itakura, S. & Ishiguro, H. Do robot appearance and speech affect people’s attitude? Evaluation through the ultimatum game in 21st IEEE International Symposium on Robot and Human Interactive Communication (RO-MAN) 809-814 (2012).

[36] Haans, A. & IJsselsteijn, W. Mediated social touch: a review of current research and future directions. Virtual Real. 9, 149-159 (2005).

[37] Haans, A. & IJsselsteijn, W. A. The virtual Midas touch: helping behavior after a mediated social touch. IEEE Trans. Haptics 2, 136-140 (2009).

[38] Fukuda, H., Shiomi, M., Nakagawa, K. & Ueda, K. ‘Midas touch’ in human-robot interaction: Evidence from event-related potentials during the ultimatum game in Proceedings of the 7th Annual ACM/IEEE International Conference on Human-Robot Interaction 131-132 (2012). https://doi.org/10.1145/2157689.2157720

[39] DiCiccio, T. J. & Efron, B. Bootstrap confidence intervals. Statist. Sci. 11, 189-212 (1996).

[40] Efron, B. & Tibshirani, R. J. An Introduction to the Bootstrap (Chapman and Hall, New York, London, 1993).

[41] Gratton, G., Coles, M. G. & Donchin, E. A new method for off-line removal of ocular artifact. Electroencephalogr. Clin. Neurophysiol. 55, 468-484 (1983).

# Acknowledgements

This work was supported by JST CREST (Grant Numbers JPMJCR18A1 and JPMJCR19A1).

## Author contributions

All authors designed the experiments, evaluated the results, and wrote the manuscript. H.F. collected the data. K.N. and M.S. created the software for the robot action and set up the robot for the experiments. H.F. and K.U. analyzed the behavioral and EEG data.

## Competing interests

The authors declare no competing interests.

## Data availability

Data supporting the findings of this study are available upon reasonable request from the corresponding author.